%% file: main.tex
\documentclass[preprint,12pt,numafflabel]{elsarticle}
\usepackage{amsmath,amssymb}
\usepackage{booktabs,multirow}
\usepackage{adjustbox}
\usepackage{placeins}
\usepackage[a4paper,margin=1in]{geometry}
\usepackage[hidelinks]{hyperref}
\begin{document}
\begin{frontmatter}
\title{Where to Focus Matters: Cubic Unfolding Interaction for Efficient Semi-Dense Feature Matching}
\author[ustc]{Leyang~Wang}
\author[ustc]{Kezhi~Wang}
\author[swust]{Hao~Zhao}
\author[ustc]{Zonghai~Chen}
\author[ucas]{\protect\\Qinglei~Wang}
\author[mbzuai]{Xingxing~Zuo}
\author[ustc]{Jikai~Wang\corref{cor1}}
\cortext[cor1]{Corresponding author.}
\address[ustc]{University of Science and Technology of China}
\address[swust]{Southwest University of Science and Technology}
\address[ucas]{University of Chinese Academy of Sciences}
\address[mbzuai]{Mohamed bin Zayed University of Artificial Intelligence}
\begin{abstract}
Image feature matching establishes reliable correspondences across views and underpins camera pose estimation, 3D reconstruction, and visual localization. Recent detector-free methods improve accuracy through attention-based interaction, but such designs suffer from substantial computational redundancy. Mamba offers a linear-complexity alternative, yet existing scanning strategies are mainly designed for single-image representation learning and lack explicit modeling of cross-image dependencies required for feature matching. To overcome these limitations, we propose CUPID, a novel detector-free Mamba matching framework that enhances cross-image interaction under a linear-complexity feature interaction paradigm. Specifically, Cubic Unfolding Scan constructs reference-centered cross-image scan paths to capture diverse pairwise dependencies, while the Prior-guided Interaction Mamba Module steers state propagation toward informative matching regions. We further introduce a training-only privileged context adaptation module that leverages frozen VGGT-$\Omega$ to enhance pairwise interaction learning without additional inference cost. Extensive experiments on multiple benchmarks demonstrate that CUPID achieves superior performance among semi-dense methods, improving the pose estimation AUC@$5^\circ/10^\circ/20^\circ$ on MegaDepth to 65.2/78.2/87.1, while maintaining a favorable accuracy-efficiency trade-off.
\end{abstract}
\end{frontmatter}

\input{sections}

\bibliographystyle{elsarticle-num}
\bibliography{references}
\end{document}

%% file: sections.tex
\begin{figure}[!htbp]
  \centering
  \includegraphics[width=\linewidth]{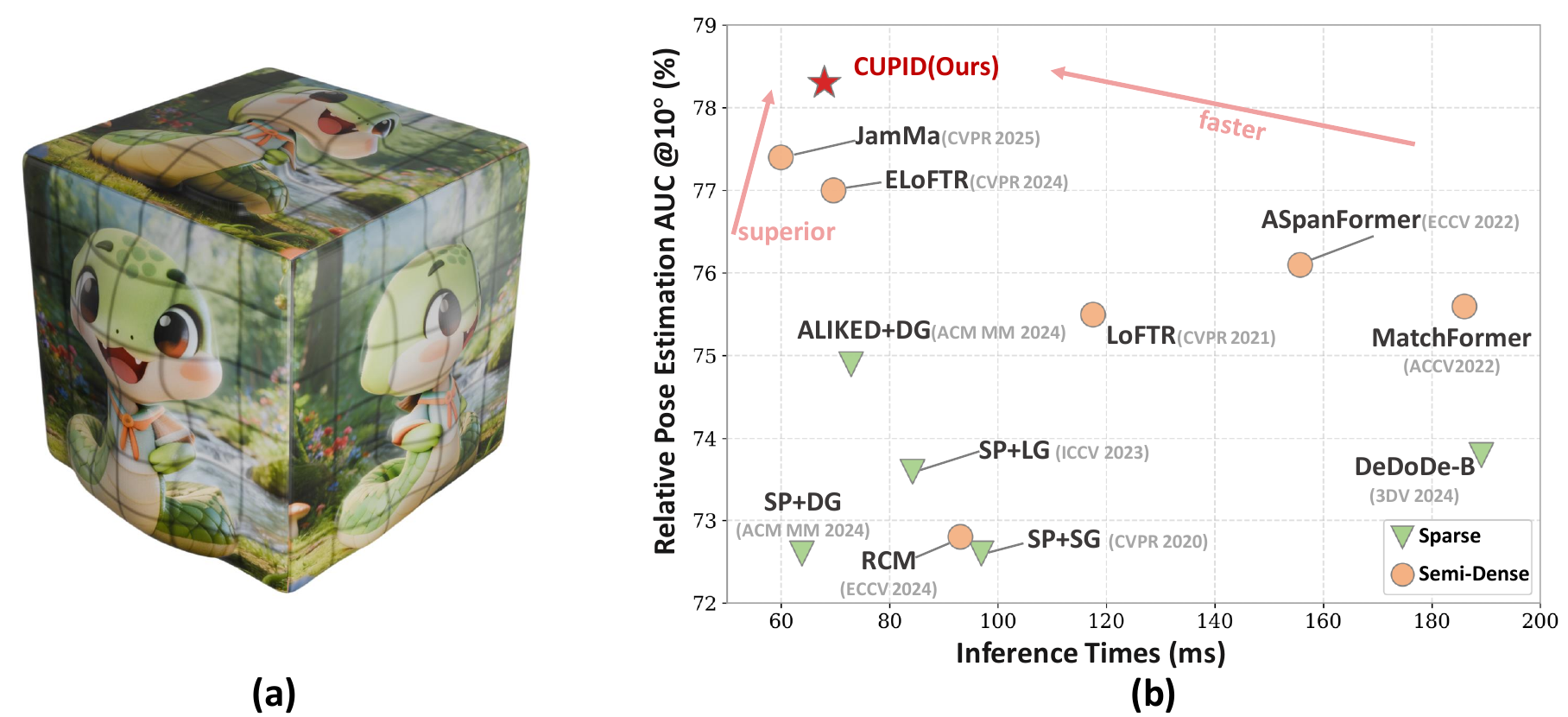}
  \caption{\textbf{Illustration of the motivation and effectiveness of CUPID.} (a) Intuitive visualization of the proposed Cubic Unfolding Scan, where protruded regions highlight the match-relevant areas that deserve stronger cross-image interaction. (b) Results of relative pose estimation on MegaDepth, showing that CUPID achieves superior performance with favorable inference efficiency.}
  \label{fig:motivation}
\end{figure}

\section{Introduction}
As a key foundation problem in computer vision, image feature matching establishes reliable correspondences across images captured from different viewpoints. It underpins a wide range of downstream applications, from providing stable geometric constraints for simultaneous localization and mapping \cite{ORBSLAM, GoodFeaturesSLAM}, to enabling cross-view associations in Structure from Motion \cite{SfMRevisited, DetectorFreeSfM, PixSfM} and supporting image retrieval across views \cite{DELG, CVNet}. Across these applications, feature matching is required not only to achieve high geometric accuracy, but also to establish sufficient reliable correspondences in complex scenes.

Existing feature matching methods can generally be categorized into three paradigms: sparse, dense, and semi-dense matching \cite{DeepMatchingSurvey}. Sparse methods typically follow a detect-then-match pipeline, detecting and describing distinctive keypoints before establishing correspondences using local descriptors~\cite{SuperPoint,SuperGlue}. Despite their efficiency, reliance on sparse keypoints limits coverage in low-texture, weakly structured, and repetitive regions. In contrast, dense methods \cite{Johan,JohanV2,DKM} estimate correspondences over nearly all image locations, providing richer geometric constraints at substantially higher cost. Represented by LoFTR \cite{LoFTR}, detector-free methods \cite{Homography, ELoFTR} pioneered a coarse-to-fine semi-dense paradigm, where dense candidate correspondences are first established at a coarse scale and then progressively refined within high-confidence regions. This paradigm has demonstrated stronger robustness than traditional sparse methods, especially under low-texture conditions and large viewpoint variations.

\begin{figure}[t]
  \includegraphics[width=0.7\linewidth]{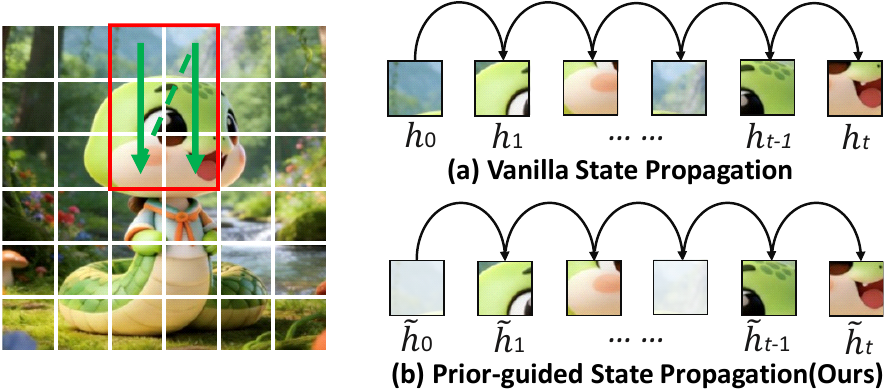}
  \centering
  \caption{\textbf{Comparison of vanilla and prior-guided state propagation.} (a) Vanilla propagation updates the hidden state along the scan path. (b) Prior-guided state propagation encourages the hidden state to concentrate more on informative regions and reduces the influence of irrelevant content.}
  \label{fig:propagation}
\end{figure}

Although semi-dense methods continue to improve matching accuracy, the computational cost of cross-image feature interaction also increases significantly. In particular, attention-based matching frameworks \cite{ASpanFormer, MatchFormer} typically model long-range dependencies through dense pairwise interactions among numerous grid tokens, introducing substantial runtime and memory overhead. To mitigate the limitation, recent efforts \cite{CasP_Peiqi, JamMa, ELoFTR} have explored various strategies to improve the efficiency of feature interaction. Among them, Mamba~\cite{Mamba} is particularly attractive for its input-dependent recurrence and efficient long-range modeling. However, efficient scanning alone is insufficient for feature matching, as existing strategies lack explicit modeling of cross-image dependencies. Adapting Mamba to pairwise correspondence estimation raises three key challenges: \textbf{how} to organize cross-image propagation, \textbf{where} to allocate its limited interaction budget, and \textbf{what} knowledge is needed to resolve viewpoint-induced ambiguity during matching.

\textbf{(1) Insufficient pairwise relational modeling.} Existing visual Mamba designs, including the four-directional scan of VMamba \cite{VMamba} and the atrous selective scan of EVMamba \cite{EfficientVMamba}, primarily target single-image representation and do not explicitly model pairwise relations. JamMa \cite{JamMa} introduces cross-image interaction via JEGO, its fixed concatenation and path-dependent scan orders impose rigid interaction patterns, limiting the modeling of diverse relations between image pairs.

\textbf{(2) Lack of explicit focus guidance.} Existing Mamba-based interactions are driven primarily by the serialized scan sequence and lack explicit guidance toward match-relevant regions. As shown in Figure \ref{fig:propagation}, the hidden state is propagated sequentially across all tokens along the scan path, causing informative regions, background content, and non-overlapping structures to participate in state propagation in a largely uniform manner. Consequently, the limited interaction capacity is dispersed over many uninformative locations, which weakens the model’s ability to concentrate on truly useful matching cues for feature matching.

\textbf{(3) Viewpoint-induced ambiguity in pairwise matching.} Large viewpoint changes, occlusions, limited overlap, and repetitive structures can yield visually plausible yet geometrically inconsistent correspondences, making reliable matching priors difficult to obtain from a single image pair. Additional views provide richer scene-level geometry, but using them at inference incurs extra computation and departs from the standard pairwise setting.

To address these issues, we first propose a Cubic Unfolding Scan that constructs reference-centered layouts under diverse spatial configurations, providing a more suitable topology for cross-image relational modeling. We further introduce Prior-guided Interaction Mamba Module (PIMM), which injects regional priors into feature propagation within the State Space Model interaction process to concentrate the limited interaction capacity on match-relevant regions. Finally, Privileged Multi-View Context Adaptation (PMVCA) transfers privileged multi-view geometric knowledge from a frozen VGGT-$\Omega$ ~\cite{VGGTOmega} teacher to the pairwise matcher during training, improving robustness under viewpoint variations without additional inference cost.

In summary, our main contributions are as follows:

\begin{itemize}
\item We propose \textbf{CUPID}, a \textbf{C}ubic \textbf{U}nfolding scan and \textbf{P}rior-guided \textbf{I}nteraction model for \textbf{D}etector-free feature matching. Its scanning method constructs reference-centered layouts under diverse spatial configurations, providing a more suitable topology for pairwise relational modeling.
\item We further propose PIMM, which introduces an explicit prior-guided interaction map to provide pairwise region priors and guide cross-image feature interaction toward more informative matching regions.
\item We further propose the PMVCA module, which leverages privileged multi-view geometry to improve the reliability of pairwise modeling without inference overhead.
\item Extensive experiments on public benchmarks demonstrate the effectiveness of CUPID, improving over previous methods by 1.1/0.8/0.6 AUC points on MegaDepth relative pose estimation at 5$^\circ$/10$^\circ$/20$^\circ$ thresholds.
\end{itemize}

\section{Related Work}
\subsection{Feature Matching}
\textbf{Sparse Matching.} Traditional methods~\cite{FAST,ORB,SIFT} rely on handcrafted detector-descriptor pipelines. Recent learning-based approaches jointly optimize keypoint detection and description, improving feature repeatability and robustness~\cite{ContextDesc,SuperPoint,D2Net,ALIKE,ALIKED,XFeat,DeDoDeV2}. SuperGlue~\cite{SuperGlue}, LightGlue~\cite{LightGlue}, and DiffGlue~\cite{DiffGlue} further enhance correspondence estimation through contextual reasoning and diffusion-based matching. Nevertheless, sparse pipelines remain constrained by limited keypoint coverage, particularly in low-texture and repetitive regions. 

\textbf{Dense Matching.} Dense methods estimate correspondences over dense image regions, providing improved coverage and geometric robustness under challenging conditions. Recent advances, such as DKM~\cite{DKM}, RoMa~\cite{Johan}, and RoMa v2~\cite{JohanV2}, further improve dense correspondence estimation and robustness. However, the high computational cost of dense matching remains a major challenge, motivating more efficient semi-dense alternatives.

\textbf{Semi-dense Matching.} Semi-dense matching aims to strike a balance between the efficiency of sparse pipelines and the coverage of dense matching. LoFTR~\cite{LoFTR} established the detector-free coarse-to-fine paradigm, demonstrating the effectiveness of cross-image interaction under challenging conditions. Subsequent methods improve semi-dense matching through efficient feature aggregation, adaptive interaction, and refined local modeling~\cite{ELoFTR,MatchFormer,ASpanFormer}. Recent works further explore correspondence-aware guidance and priors, including region-aware matching~\cite{PRISM}, dynamic covisibility-aware Transformers~\cite{CoMatch}, foundation-model-based enhancement~\cite{IMD}, and cascaded correspondence priors~\cite{CasP_Peiqi}. In particular, CoMatch~\cite{CoMatch} leverages predicted covisibility scores to reweight features and guide attention-based aggregation. However, in Transformer architectures, covisibility guidance primarily reweights dense pairwise affinities without altering how global context is stored. In contrast, CUPID addresses an SSM-specific bottleneck under linear-complexity modeling: preventing non-overlapping regions from diluting the fixed-capacity recurrent hidden state during sequential cross-image propagation.

\subsection{Mamba Models}
State Space Models (SSMs) \cite{S4,Mamba} originate from classical state-space modeling \cite{LinearSystem} and are revitalized by Mamba through input-dependent selective parameterization and hardware-aware selective scan, enabling linear-complexity sequence modeling. Given a feature map $\mathbf{X} \in \mathbb{R}^{H \times W \times C}$, a serialization operator $\Pi(\cdot)$ transforms it into a sequence:
\begin{equation}
\mathbf{S}=\Pi(\mathbf{X})=\{\mathbf{x_t}\}_{t=1}^{T}, \ T=HW,
\end{equation}
where $\mathbf{x_t} \in \mathbb{R}^{C}$ denotes the token at step $t$. Mamba models sequence dependencies through recurrent state updates:
\begin{equation}
\mathbf{h_t} = \mathbf{\bar{A}_t} \mathbf{h_{t-1}} + \mathbf{\bar{B}_t} \mathbf{x_t}, \
\mathbf{y_t} = \mathbf{\bar{C}_t} \mathbf{h_t} + D \mathbf{x_t},
\label{eq:mamba_output}
\end{equation}
where $\mathbf{h}_t$ and $\mathbf{h}_0$ denote the hidden state and its initial state, respectively, $\mathbf{y}_t$ denotes the output, while $\mathbf{\bar{A}_t}$, $\mathbf{\bar{B}_t}$, $\mathbf{\bar{C}_t}$, and $D$ denote the state transition, input projection, output projection, and skip terms, respectively. The input-dependent transitions enable selective propagation and filtering along the sequence.
Inspired by ViT~\cite{ViT}, Vim~\cite{VisionMamba} and VMamba~\cite{VMamba} extend Mamba to visual representation learning through bidirectional and four-directional scans, respectively. Compared with attention-based architectures, Mamba provides an efficient alternative for long-range interaction by avoiding explicit dense token-to-token computation.~\cite{LocalMamba,EfficientVMamba,QuadMamba}.

\section{Methods}
\begin{figure}[!htbp]
  \centering
  \includegraphics[width=\linewidth]{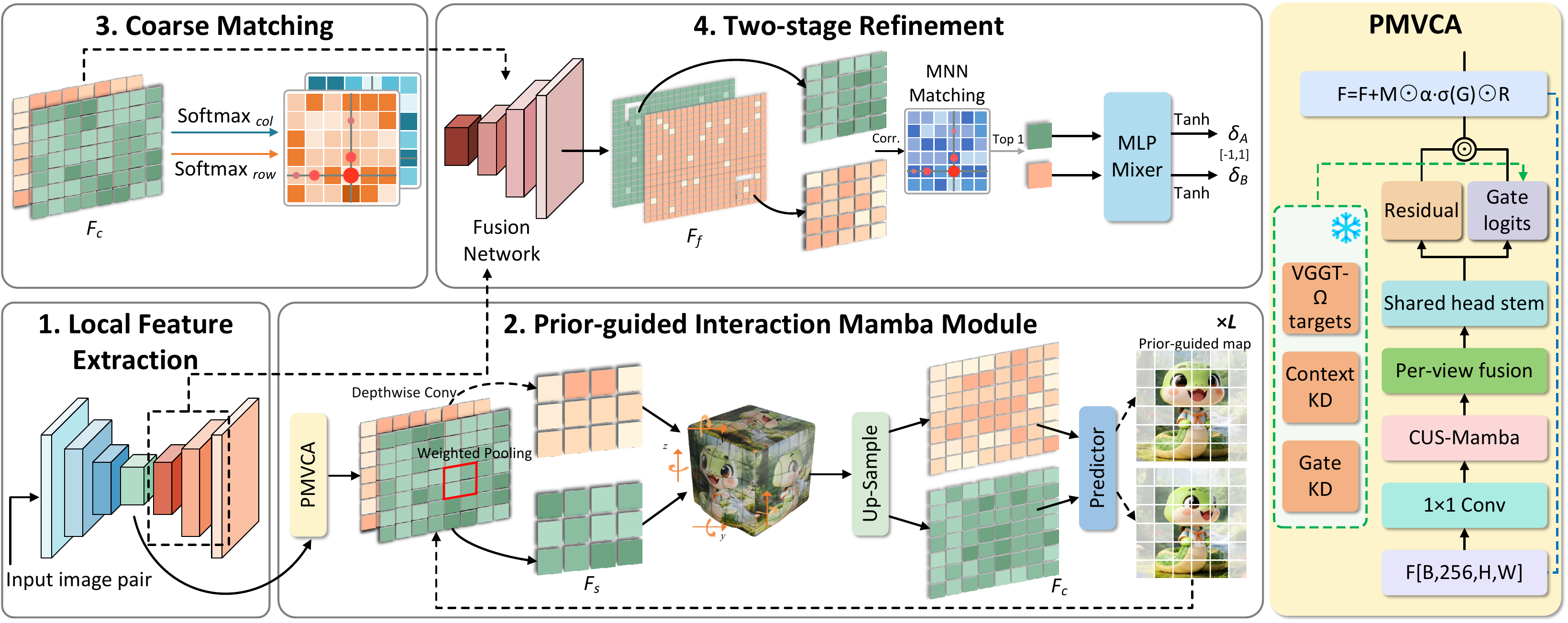}
  \caption{\textbf{Overall pipeline of CUPID.} (1) Local feature extraction first produces coarse and fine feature maps from the input image pair. 
(2) The prior-guided interaction Mamba module constructs pairwise interactions based on the proposed Cubic Unfolding Scan and emphasizes match-relevant regions. (3) Many-to-one matching is computed on the coarse features. (4) A two-stage refinement further refines coarse correspondences to sub-pixel accuracy. Right: the architecture of the PMVCA block.}
  \label{pipeline}
  \label{fig3}
\end{figure}
The overall framework of CUPID is illustrated in Figure \ref{fig3}. Given a pair of input images $\mathbf{I}^{A}$ and $\mathbf{I}^{B}$, a CNN-based feature extractor first produces coarse and fine features $\mathbf{F}_{c}$ and $\mathbf{F}_{f}$. The coarse features are then processed by PIMM for cross-image interaction with prior-guided state propagation. The enhanced coarse features are fused with $\mathbf{F}_{f}$ and refined through the Coarse-to-Fine module to obtain final correspondences. During training, PMVCA leverages privileged multi-view knowledge from the VGGT-$\Omega$ to improve interaction-prior reliability without additional inference cost.

\subsection{Local Feature Extraction}
Given an input image pair $\mathbf{I}^{A}, \mathbf{I}^{B} \in \mathbb{R}^{H \times W \times 3}$, we first employ ConvNeXt V2~\cite{Woo2023ConvNeXtV2} as the backbone to extract hierarchical feature representations, producing local coarse features $\mathbf{F}_{c} \in \mathbb{R}^{H_1 \times W_1 \times C_1}$ and fine features $\mathbf{F}_{f} \in \mathbb{R}^{H_2 \times W_2 \times C_2}$, which can be written as
\begin{equation}
\begin{aligned}
\mathbf{F}_{c}^{A,B}, \mathbf{F}_{f}^{A,B} = \mathrm{Extractor}(\mathbf{I}^A,\mathbf{I}^B).
\end{aligned}
\end{equation}

\subsection{Cubic Unfolding Scan}

\begin{figure}[!htbp]
  \centering
  \includegraphics[width=\linewidth]{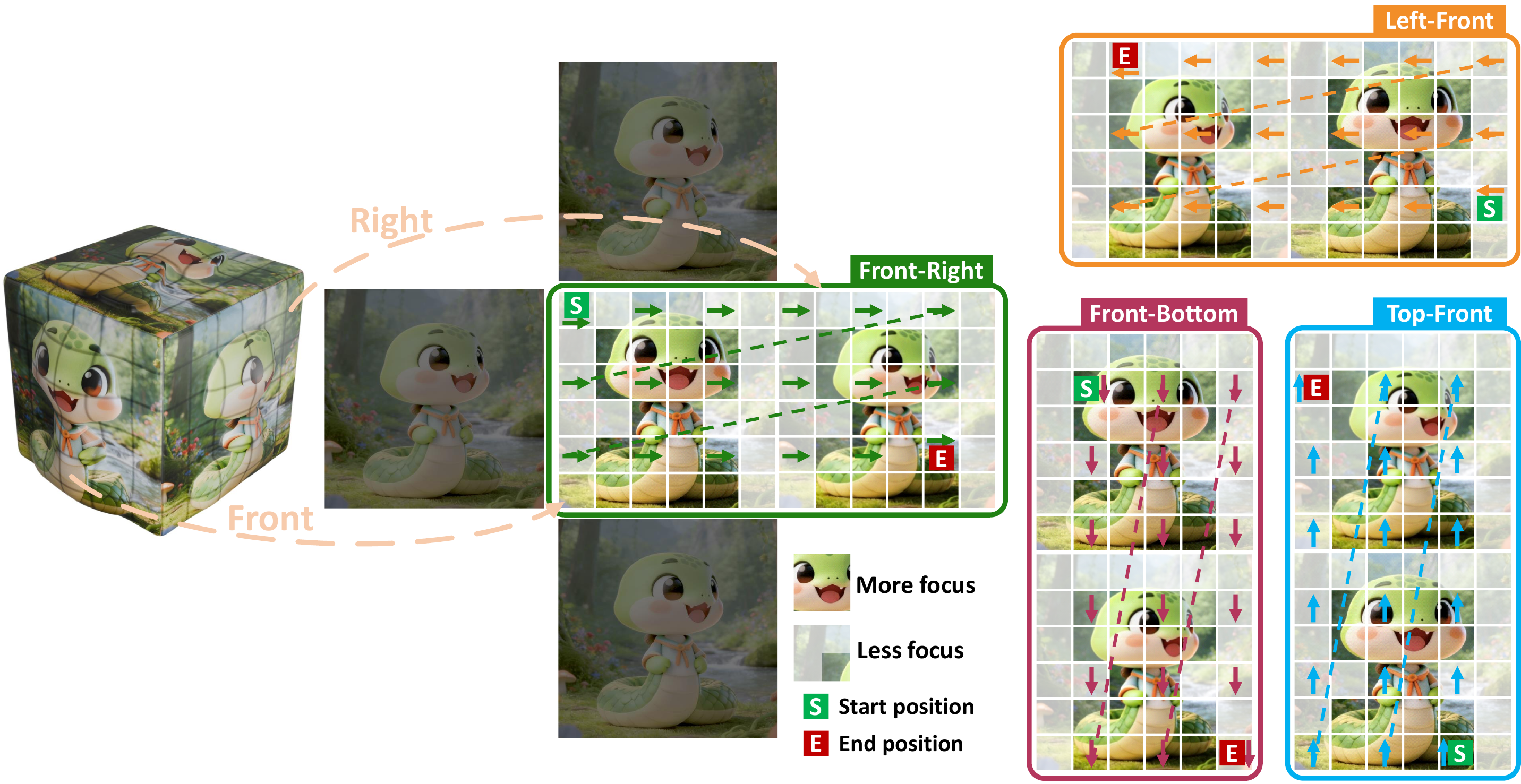}
  \caption{\textbf{Cubic Unfolding Scan.} The image pair is organized into multiple unfolded spatial configurations inspired by cubic layouts, where all scans start from the reference-image face. The arrows indicate the scanning directions and state propagation paths, forming reference-centered cross-image interaction paths.}
  \label{cubic_unfolding_scan}
\end{figure}

\textbf{Grid-to-Sequence Scan.} As illustrated in Figure \ref{cubic_unfolding_scan}, we treat the downsampled scan-level feature $\mathbf{F}_s^A$ as the reference face and arrange $\mathbf{F}_s^B$ in its four relative directions thereby constructing four reference-centered joint concatenation layouts. Since this multi-directional joint organization is conceptually analogous to unfolding a cube onto a plane, we refer to this scanning strategy as \textbf{Cubic Unfolding Scan}.

Given the input $\mathbf{F}_s^A$ and $\mathbf{F}_s^B$, we construct four joint concatenation configurations to model cross-image interaction under different relative spatial arrangements:

\begin{equation}
    \begin{gathered}
    \mathbf{X}^{r} = \mathrm{Concat}_h(\mathbf{F}_{s}^{A}, \mathbf{F}_{s}^{B}),  \
    \mathbf{X}^{l} = \mathrm{Concat}_h(\mathbf{F}_{s}^{B}, \mathbf{F}_{s}^{A}),  \\
    \mathbf{X}^{b} = \mathrm{Concat}_v(\mathbf{F}_{s}^{A}, \mathbf{F}_{s}^{B}),  \
    \mathbf{X}^{t} = \mathrm{Concat}_v(\mathbf{F}_{s}^{B}, \mathbf{F}_{s}^{A}), 
    \end{gathered}
\end{equation}
where $\mathrm{Concat}_h$ and $\mathrm{Concat}_v$ denote horizontal and vertical concatenation, respectively, we apply stride-based sampling and directional scanning to the concatenated features,

\begin{equation}
\begin{gathered}
\mathbf{X}_{p,q}^{d} = \mathbf{X}^{d}[p::z,\; q::z], \ d \in \{r,l,b,t\}, \\
\mathbf{S}_1,\mathbf{S}_2 = \mathrm{Scan}_h(\mathbf{X}_{p,q}^{d_1}), \ d_1 \in \{r,l\}, \\
\mathbf{S}_3,\mathbf{S}_4 = \mathrm{Scan}_v(\mathbf{X}_{p,q}^{d_2}), \ d_2 \in \{b,t\}, \\
\mathbf{S}_2,\mathbf{S}_4 \leftarrow \mathrm{Reverse}(\mathbf{S}_2,\mathbf{S}_4),
\end{gathered}
\end{equation}
where $[p::z,\; q::z]$ denotes stride-$z$ sampling from indices $(p,q)$ along the two dimensions, with $z=2$. Horizontal scanning is applied to the right/left concatenated features, while vertical scanning is applied to the bottom/top ones. The sequences $\mathbf{S}_2$ and $\mathbf{S}_4$ are reversed. For the four scan branches, the sampling offsets are set to $(p_i, q_i) \in \{(0,0), (0,1), (1,0), (1,1)\}$, where $i \in \{1,2,3,4\}$. The directional sequences are then processed by four parallel Mamba blocks to model long-range interactions along different unfolded scan topologies.

\textbf{Sequence-to-Grid Reconstruction.} After sequence modeling, the linearized sequences are restored to 2D feature grids. Specifically, we define four reconstruction feature maps, where $\mathbf{Y}_1, \mathbf{Y}_2\in \mathbb{R}^{H_s \times 2W_s \times C_s}$ correspond to the horizontally concatenated layouts, and $\mathbf{Y}_3, \mathbf{Y}_4\in \mathbb{R}^{2H_s \times W_s \times C_s}$ correspond to the vertically concatenated layouts. After reversing the order of $\tilde{\mathbf{S}}_2$ and $\tilde{\mathbf{S}}_4$, the directional sequences are then reconstructed to their corresponding spatial positions,
\begin{equation}
\begin{gathered}
\mathbf{Y}_i[p::z,\; q::z]=\tilde{\mathbf{S}}_i, \quad i \in \{1,2,3,4\}, \\
(\mathbf{Y}_1^L, \mathbf{Y}_1^R) = \mathrm{Split}_w(\mathbf{Y}_1), \
(\mathbf{Y}_2^L, \mathbf{Y}_2^R) = \mathrm{Split}_w(\mathbf{Y}_2), \\
(\mathbf{Y}_3^T, \mathbf{Y}_3^B) = \mathrm{Split}_h(\mathbf{Y}_3), \
(\mathbf{Y}_4^T, \mathbf{Y}_4^B) = \mathrm{Split}_h(\mathbf{Y}_4), \\
\tilde{\mathbf{F}}_s^A = \mathbf{Y}_1^L + \mathbf{Y}_2^R + \mathbf{Y}_3^T + \mathbf{Y}_4^B, \\
\tilde{\mathbf{F}}_s^B = \mathbf{Y}_1^R + \mathbf{Y}_2^L + \mathbf{Y}_3^B + \mathbf{Y}_4^T,
\end{gathered}
\end{equation}
where $\mathrm{Split}_w$ and $\mathrm{Split}_h$ denote equal splitting along the  horizontal and vertical dimensions, respectively. The reconstructed feature maps $\tilde{\mathbf{F}}_s^A$ and $\tilde{\mathbf{F}}_s^B$ are obtained by splitting the reconstructed directional tensors and summing the corresponding parts from the same image across scan paths.

\begin{figure}[!htbp]
  \centering
  \includegraphics[width=0.8\linewidth]{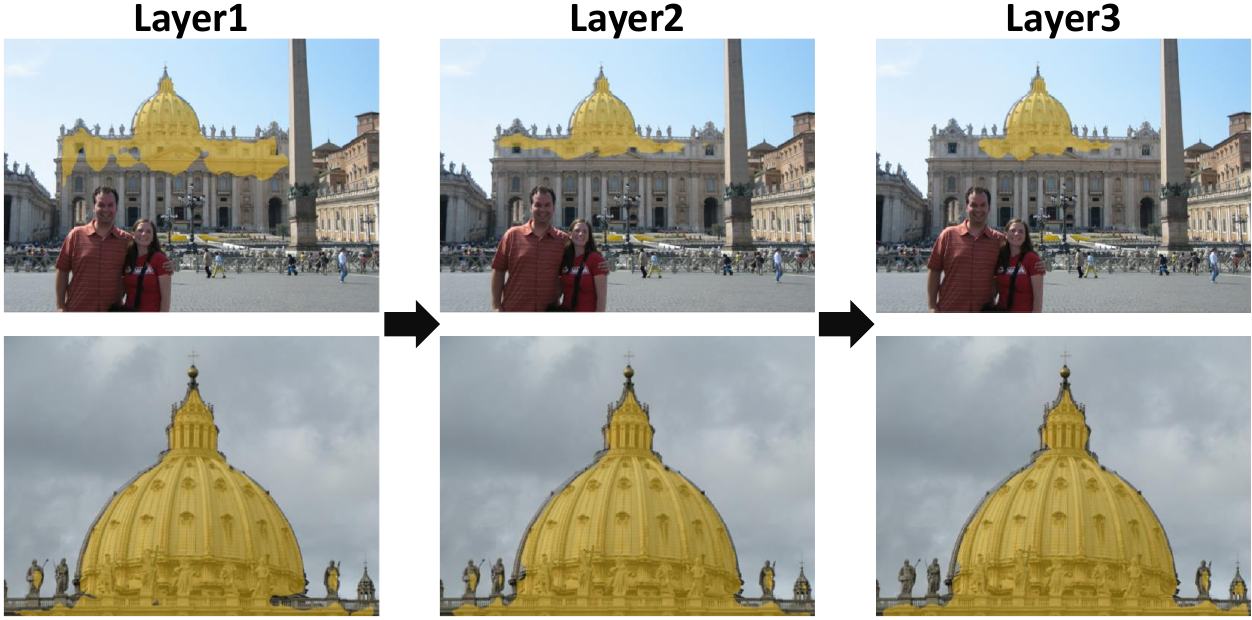}
  \caption{\textbf{Illustration of progressive prior-guided focus across layers.} The yellow regions denote the prior-guided areas that deserve stronger focus, the prior progressively guides the model to focus on the most informative local regions.}
  \label{fig:prior_focus}
\end{figure} 

\subsection{Prior-guided Interaction}
Although the selective state propagation in Eq.~(\ref{eq:mamba_output}) enables adaptive information filtering, it lacks explicit guidance to prioritize match-relevant regions during cross-image interaction. To address this limitation, we construct a prior-guided interaction map as shown in Figure \ref{fig:prior_focus} that identifies informative matching regions and inject it into Mamba module to modulate state propagation and feature interaction. We define a general prior-guided modulation function $\mathcal{F}(\cdot,\cdot)$ to inject the interaction prior into the current token representation,
\begin{equation}
\tilde{\mathbf{x}}_t = \mathcal{F}(\mathbf{x}_t, \mathbf{p}_t),
\label{modulation_function}
\end{equation}
where $\mathbf{p}_t$ denotes the prior guidance token at step $t$ obtained from the prior-guided interaction map $\mathbf{P}$ projected onto the scan sequence. The hidden state $\tilde{h}_t$ can then be rewritten as
\begin{equation}
\begin{aligned}
\tilde{\mathbf{h}}_t &= \bar{\mathbf{A}}_t \tilde{\mathbf{h}}_{t-1} + \bar{\mathbf{B}}_t \mathcal{F}(\mathbf{x}_t,\mathbf{p}_t) \\
    &= \left(\prod_{j=1}^{t}\bar{\mathbf{A}}_j\right) \mathbf{h}_0
    + \sum_{k=1}^{t}\left(\prod_{j=k+1}^{t}\bar{\mathbf{A}}_j\right)\bar{\mathbf{B}}_k \mathcal{F}(\mathbf{x}_k, \mathbf{p}_k) .
\end{aligned}
\end{equation}

Expanding the recurrence shows that the prior-guided tokens from previous steps are recursively propagated to the current hidden state. Consequently, the injected prior guidance progressively influences hidden state evolution and is ultimately reflected in the output representation. To support the above prior-guided modulation and weighted pooling, we predict single-channel \textbf{Prior-guided Interaction Map} $\mathbf{P} \in \mathbb{R}^{H_c \times W_c \times 1}$ from the input feature map. Given the coarse feature $\mathbf{F}_c \in \mathbb{R}^{H_c \times W_c \times C_c}$, we employ a lightweight predictor composed of a $3 \times 3$ depthwise convolution, a ReLU activation, and a $1 \times 1$ convolution to generate the prior-guided interaction score map
\begin{equation}
\mathbf{P} = \mathrm{Conv}_{1\times1}\bigl(\mathrm{ReLU}(\mathrm{Conv}_{3\times3}(\mathbf{F}_c))\bigr) .
\end{equation}

\textbf{Prior-guided Feature Modulation.} For the modulation function $\mathcal{F}$ in Eq.~(\ref{modulation_function}), we adopt a lightweight modulation design consisting of two schemes: a depthwise-convolution scheme and a pooling scheme, as in Eq.~(\ref{dw_modulation}) and Eq.~(\ref{pool_modulation}) following prior methods~\cite{ELoFTR, CoMatch, CasP_Peiqi} that further downsample coarse feature maps before subsequent processing. 

For coarse feature $\mathbf{F}^A_c$, we denote the local token at each location as $\mathbf{x}^A_c$. We first modulate $\mathbf{x}^A_c$ with the prior-guided interaction map $\mathbf{P}^A$ to enhance informative matching regions while attenuating irrelevant responses, followed by a depthwise convolution for lightweight local aggregation:
\begin{equation}
\tilde{\mathbf{x}}_{dw}^{A} = \mathrm{DWConv}(\mathbf{P}^{A} \odot \mathbf{x}_{c}^{A}).
\label{dw_modulation}
\end{equation}
We introduce a prior-guided weighted pooling scheme to aggregate neighborhood features. Given the local neighborhood $\Omega(u)$ of size $n\times n$ centered at position $u$, we compute the normalized aggregation weights based on the prior scores:
\begin{equation}
\alpha_u(v)=\frac{\exp(\mathbf{P}^{B}(v))}{\sum_{v' \in \Omega(u)} \exp(\mathbf{P}^{B}(v'))},
\end{equation}
the aggregated feature at position $\mathbf{u}$ is then computed as
\begin{equation}
\tilde{\mathbf{x}}^{B}(u)=\sum_{v\in\Omega(u)} \alpha_u(v)\, \mathbf{x}_{c}^{B}(v),
\label{pool_modulation}
\end{equation}
applying the above weighted local aggregation to all spatial locations, we obtain the full aggregated feature map $\tilde{\mathbf{x}}_{pool}^{B}$.

\subsection{Privileged Multi-View Context Adaptation}
Although pairwise matching models operate on two views during inference, additional views can provide richer context for resolving viewpoint-induced ambiguity. To exploit such privileged information without changing the inference pipeline, we introduce Privileged Multi-View Context Adaptation (PMVCA), a lightweight adaptation module that leverages a frozen VGGT-$\Omega$ teacher. During training, VGGT-$\Omega$ receives the image pair together with additional context views and produces multi-view enhanced representations. The difference between multi-view and pairwise representations is treated as privileged context knowledge and transferred to a lightweight student adapter inserted into the pairwise matcher. Specifically, PMVCA predicts a residual feature $\mathbf{R}$ and a spatial gate $\mathbf{G}$ to adapt the pairwise features,
\begin{equation}
\mathbf{F}^{+}
=\mathbf{F}
+\mathbf{M}\odot\alpha\cdot\sigma(\mathbf{G})\odot\mathbf{R},
\end{equation}
where $\mathbf{M}$ denotes the valid-region mask that prevents updates on invalid or padded regions, and $\alpha$ controls the update magnitude. A context alignment loss and a geometry utility loss supervise the residual and gate branches, respectively. Details of losses and architectures are provided in the supplementary material. The teacher, context views, and auxiliary losses are removed during inference, leaving the original two-view matching pipeline unchanged.

\subsection{Coarse-to-Fine Matching Module}
\textbf{Coarse Matching.} Based on the fused coarse features $\hat{\mathbf{F}}_c^{A,B}$ in Figure~\ref{pipeline}, we compute the coarse similarity matrix~\cite{XoFTR,LoFTR},
\begin{equation}
\mathbf{S}_c(i,j)=\frac{\langle \hat{\mathbf{F}}_c^A(i),\, \hat{\mathbf{F}}_c^B(j) \rangle}{\tau},
\end{equation}
$\tau$ is a temperature parameter controlling the sharpness of the similarity distribution. Following the bidirectional many-to-one strategy~\cite{JamMa}, we obtain directional matching probabilities via row-wise \begin{equation}
\mathbf{Q}_{A \rightarrow B} = \operatorname{Softmax}_{\mathrm{row}}(\mathbf{S}_c), \
\mathbf{Q}_{B \rightarrow A} = \operatorname{Softmax}_{\mathrm{col}}(\mathbf{S}_c),
\label{eq:coarse_prob}
\end{equation}
we retain maxima above confidence threshold $\theta$ and obtain the coarse match set $\mathbf{M}_c=\mathbf{M}_{A\to B}\cup\mathbf{M}_{B\to A}$. \\
\textbf{Two-stage Refinement.} Given coarse correspondences $\mathbf{M}_c$, we perform fine-level matching followed by sub-pixel refinement. For each coarse match, paired $5\times5$ windows are extracted from $\mathbf{F}_f^A$ and $\mathbf{F}_f^B$ and processed by an MLP-Mixer to obtain the local similarity matrix $\mathbf{S}_f\in\mathbb{R}^{M\times25\times25}$. Fine-level matching probabilities are computed as
\begin{equation}
\mathbf{Q}_f = \operatorname{Softmax}_{\mathrm{row}}(\mathbf{S}_f)\odot
\operatorname{Softmax}_{\mathrm{col}}(\mathbf{S}_f),
\label{eq:fine_prob}
\end{equation}
we further refine each match in $\mathbf{M}_f$ by predicting sub-pixel offsets $\boldsymbol{\delta}_{A,B}\in[-1,1]^{M\times2}$ from aggregated local features. The offsets are constrained by a Tanh activation and applied to obtain the final correspondences:
\begin{equation}
\mathbf{M}_{sub}=\mathbf{M}_f(\boldsymbol{\delta}_A,\boldsymbol{\delta}_B).
\label{eq:subpixel_match}
\end{equation}

\subsection{Supervision}
During training, the model is optimized end-to-end under a multi-term objective, which includes the coarse matching loss, fine matching loss, refinement loss and prior-guided map prediction loss. First, to supervise $\mathbf{Q}_{A \rightarrow B}$ and $\mathbf{Q}_{B \rightarrow A}$ of coarse matching, we apply the Focal Loss \cite{focalloss} as
\begin{equation}
\mathcal{L}_c = \mathrm{FL}(\mathbf{Q}_{A \to B}, \hat{\mathbf{Q}}_c) + \mathrm{FL}(\mathbf{Q}_{B \to A}, \hat{\mathbf{Q}}_c),
\end{equation}
where $\hat{\mathbf{Q}}_c$ denotes the ground-truth coarse correspondence matrix. For fine-level matching, we predict a local matching matrix $\mathbf{Q}_f$ for each coarse correspondence in $\mathbf{M}_c$ and supervise it with the corresponding ground-truth matrix $\hat{\mathbf{Q}}_f$ using Focal Loss. Similar to XoFTR \cite{XoFTR}, we supervise the sub-pixel refinement using the symmetric epipolar distance:
\begin{equation}
\mathcal{L}_s
=
\frac{1}{|\mathbf{M}_f|}
\sum_{(\mathbf{x},\mathbf{y})}
|\mathbf{x}^\top \mathbf{E}\mathbf{y}|^2
\left(
\frac{1}{\|\mathbf{E}^\top \mathbf{x}\|_{0:2}^2}
+
\frac{1}{\|\mathbf{E}\mathbf{y}\|_{0:2}^2}
\right),
\label{eq:subpixel_loss}
\end{equation}
where $\mathbf{x}$ and $\mathbf{y}$ denote the homogeneous coordinates of the refined correspondence, and $\mathbf{E}$ is the ground-truth essential matrix. To supervise the prior-guided map, we generate binary ground-truth labels from two-view geometry. Specifically, a grid point is labeled as match-relevant if, after warping with the ground-truth depth and camera pose, it falls inside the other image and satisfies a depth-consistency constraint; otherwise, it is labeled as match-irrelevant. The prior-guided map $\mathbf{P}^\ell$ is supervised at layers
$\ell \in \{2,\dots,L\}$ using binary cross-entropy by the ground truth $\hat{\mathbf{P}}^\ell$:
\begin{equation}
\begin{aligned}
\mathcal{L}_{\mathrm{prior}}
=
\frac{1}{L-1}
\sum_{\ell=2}^{L}
\frac{1}{2}
\Big[
&\operatorname{BCE}\!\left(\hat{\mathbf{P}}_A^\ell,\mathbf{P}_A^\ell\right)
+
\operatorname{BCE}\!\left(\hat{\mathbf{P}}_B^\ell,\mathbf{P}_B^\ell\right)
\Big].
\end{aligned}
\label{eq:lcovi}
\end{equation}

\begin{table}[th]
  \renewcommand{\arraystretch}{0.9}
  \centering
  \setlength{\tabcolsep}{2.4pt}
  \begin{adjustbox}{max width=\linewidth}
\begin{tabular}{@{}clcccccccc@{}}
    \toprule
    \raisebox{-2ex}[0pt][0pt]{Category} & 
    \raisebox{-2ex}[0pt][0pt]{Method}
    & \multicolumn{3}{c}{Relative Pose Estimation $\uparrow$}
    & \multicolumn{3}{c}{Homography Estimation $\uparrow$}
    & \multicolumn{2}{c}{Efficiency $\downarrow$} \\
    
    \cmidrule(lr){3-5}
    \cmidrule(lr){6-8}
    \cmidrule(lr){9-10}

    & & AUC@5$^\circ$ & AUC@10$^\circ$ & AUC@20$^\circ$
      & AUC@3px & AUC@5px & AUC@10px
      & FLOPs (G) & Time (ms) \\

    \midrule

    \multirow{6}{*}{Sparse}
    & XFeat         & 44.2 & 58.2 & 69.2 & 63.3 & 74.0 & 84.0 & 15.7   & 14.2 \\
    & SP  + SG      & 57.6 & 72.6 & 83.5 & 53.9 & 68.3 & 81.7 & 480.2  & 96.9 \\
    & SP  + LG      & 58.8 & 73.6 & 84.1 & 54.2 & 68.3 & 81.5 & 459.9  & 84.2 \\
    & SP  + DG      & 57.4 & 72.6 & 83.6 & 57.6 & 69.7 & 81.4 & 373.0  & 63.8 \\
    & DeDoDe$_B$    & 61.1 & 73.8 & 83.0 & 67.7 & 77.3 & 86.0 & 1268.2 & 189.1 \\
    & DeDoDe$_G$    & 62.8 & 76.3 & 85.8 & 67.4 & 77.7 & 86.2 & 1304.8 & 329.5 \\

    \midrule

    \multirow{2}{*}{Dense}
    & DKM           & 67.3 & 79.7 & 88.1 & 71.3 & 80.6 & 88.5 & 1424.5 & 554.2 \\
    & RoMa          & 68.5 & 80.6 & 88.8 & 72.2 & 81.2 & 89.1 & 2014.3 & 824.9 \\

    \midrule

    \multirow{6}{*}{Semi-Dense}
    & LoFTR         & 62.1 & 75.5 & 84.9 & 65.9 & 75.6 & 84.6 & 815.4  & 117.5 \\
    & MatchFormer   & 62.0 & 75.6 & 84.9 & 65.0 & 73.1 & 81.2 & 811.1  & 186.0 \\
    & ASpanFormer   & 62.6 & 76.1 & 85.7 & 67.4 & 76.9 & 85.6 & 882.3  & 155.7 \\
    & ELoFTR        & 63.7 & 77.0 & 86.4 & 66.5 & 76.4 & 85.5 & 968.8  & 69.6 \\
    & JamMa         & 64.1 & 77.4 & 86.5 & \textbf{68.1} & 77.0 & 85.7 & 202.9  & 59.9 \\
    & Ours & \textbf{65.2} & \textbf{78.2} & \textbf{87.1}
           & \textbf{68.1} & \textbf{77.2} & \textbf{86.2}
           & 229.9 & 68.9 \\

    \bottomrule
  \end{tabular}
\end{adjustbox}

  \caption{Comparison of relative pose estimation and efficiency on MegaDepth-1500, and homography estimation on HPatches.}
  \label{tab:pose_efficiency}
\end{table}

\section{Experiments}
\subsection{Implementation Details}
We adopt ConvNeXt V2-N \cite{Woo2023ConvNeXtV2} as the backbone and stack PIMM for $L=4$ layers. In the downsampling stage, we employ a depthwise convolution with stride 2 followed by a pooling operation with stride 2, resulting in an overall $4\times$ reduction in spatial resolution. The feature dimensions for coarse matching and fine matching are set to 256 and 64, respectively. The local window size used in the refinement stage is set to $5\times5$. The loss weight $\gamma$ is set to 0.25. We train the network with an initial learning rate of $2\times10^{-4}$ on the MegaDepth \cite{MegaDepth}. Training is conducted on the MegaDepth dataset using 8 NVIDIA 4090 GPUs for approximately 8 hours, with a total batch size of 8. Input images are resized to $832\times832$. During inference, all the models are evaluated on a single NVIDIA 4090 GPU.

\subsection{Relative Pose Estimation}

\begin{table}[t]
  \renewcommand{\arraystretch}{0.9}
  \centering
  \setlength{\tabcolsep}{3pt}
  \begin{adjustbox}{max width=\linewidth}
\begin{tabular}{@{}lcccc@{}}
    \toprule
    \raisebox{-2ex}[0pt][0pt]{Method} &\raisebox{-2ex}[0pt][0pt]{Times (ms)} & \multicolumn{3}{c}{Pose est. AUC $\uparrow$} \\
    \cmidrule(lr){3-5}
    & & @5$^\circ$ & @10$^\circ$ & @20$^\circ$ \\
    \midrule
    SP + SG  &35.8   & 16.5 & 32.2 & 48.8 \\
    SP + LG  &22.9   & 15.9 & 32.2 & 49.7 \\
    LoFTR    &49.2   & 20.7 & 37.7 & \textbf{53.4} \\
    JamMa    &26.6   & 18.5 & 35.6 & 51.3 \\
    Ours     &40.3   & \textbf{20.8} (\textbf{$\uparrow$2.3}) & \textbf{37.8} (\textbf{$\uparrow$2.2}) & 53.3 (\textbf{$\uparrow$2.0}) \\
    \bottomrule
  \end{tabular}
\end{adjustbox}
  \caption{Relative pose estimation results on ScanNet-1500.}
  \label{tab:scannetpose}
\end{table}

\textbf{Datasets.} We evaluate relative pose estimation on two widely used datasets, MegaDepth and ScanNet \cite{ScanNet}, representing outdoor and indoor scenarios, respectively. MegaDepth is a large-scale outdoor dataset built from sparse 3D reconstructions, containing 196 scenes and approximately 130K images. Following the standard protocol \cite{LoFTR}, we use the MegaDepth-1500 split with image pairs from \textit{Sacre Coeur} and \textit{St. Peter’s Square}, resized to $832\times832$. ScanNet is an indoor dataset containing 1,613 scenes with ground-truth camera poses and depth maps. Besides, we adopt the standard ScanNet-1500 split for evaluation and resize the input images to $640\times480$. \\
\textbf{Evaluation Protocol.} Following \cite{DiffGlue, JamMa}, we use LO-RANSAC \cite{LO-RANSAC} to estimate essential matrix from the predicted correspondences for all methods, we report the area under the cumulative error curve (AUC) of the relative pose error at angular thresholds of $5^\circ$, $10^\circ$, and $20^\circ$. We further compare computational efficiency in terms of FLOPs and inference time. \\
\noindent \textbf{Results.} Table~\ref{tab:pose_efficiency} reports the relative pose estimation accuracy and efficiency comparison on MegaDepth. Among semi-dense methods, our method achieves the best performance. At the same time, CUPID maintains a moderate runtime overhead compared with JamMa while improving pose estimation accuracy. It also requires substantially fewer FLOPs than attention-based matchers while maintaining comparable or lower runtime. Although dense matching methods achieve better matching performance, our approach is 8$\times$ and 12$\times$ faster than DKM and RoMa, respectively. On ScanNet, as shown in Table~\ref{tab:scannetpose}, our method improves over JamMa by 2.3/2.2/2.0\% and performs on par with LoFTR, achieving slightly higher AUC@5$^\circ$ and AUC@10$^\circ$ with lower runtime.

\begin{figure}[t]
  \centering
  \includegraphics[width=1\linewidth]{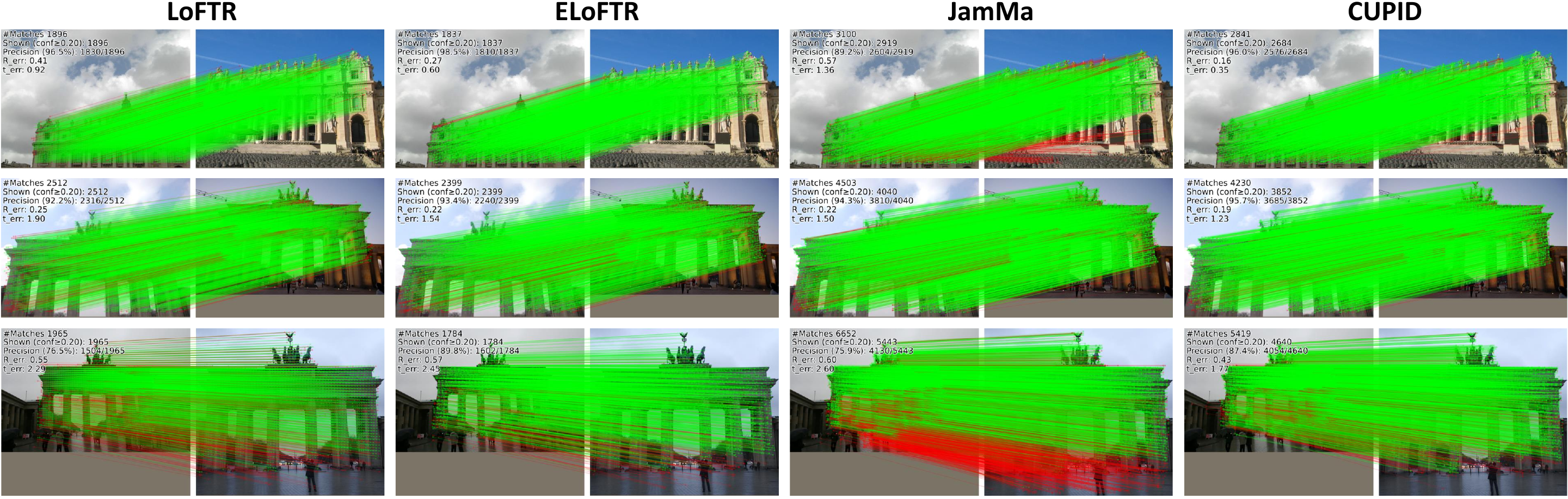}
  \caption{Qualitative comparison on relative pose estimation. Our CUPID achieves the smallest rotation error ($R_{\text{err}}$) and translation error ($t_{\text{err}}$) among all compared methods, also produces denser correspondences than others.}
  \label{cubic_scan}
\end{figure}

\subsection{Homography Estimation}
\noindent \textbf{Dataset.} We evaluate our method on HPatches~\cite{HPatches} following the protocol of~\cite{LoFTR,ELoFTR}. The benchmark contains 108 sequences with viewpoint and illumination variations, where each sequence consists of one reference image and five query images. \\
\textbf{Evaluation Protocol.} Following the LoFTR, we evaluate homography estimation using the mean reprojection error of corner points and report AUC scores at thresholds of 3, 5, and 10 pixels. We employ RANSAC for all methods and resize images with the shorter side set to 480.\\
\textbf{Results.} Table~\ref{tab:pose_efficiency} reports the homography estimation results on HPatches. Our method achieves the best performance among semi-dense approaches, obtaining 68.1\%, 77.2\%, and 86.2\% AUC at 3px, 5px, and 10px thresholds, respectively. It consistently outperforms semi-dense baselines, including ELoFTR and ASpanFormer, demonstrating the effectiveness of our prior-guided interaction for robust correspondence estimation under viewpoint and illumination variations.

\subsection{Visual Localization}
\begin{table}[htbp]
  \renewcommand{\arraystretch}{0.85}
  \centering
  \setlength{\tabcolsep}{8pt}
  \begin{adjustbox}{max width=\linewidth}
\begin{tabular}{@{}lcc@{}}
    \toprule
    \raisebox{-2ex}[0pt][0pt]{Method} 
    & \multicolumn{1}{c}{DUC1$\uparrow$}
    & \multicolumn{1}{c}{DUC2$\uparrow$} \\
    \cmidrule(lr){2-2} \cmidrule(lr){3-3}
    & \multicolumn{2}{c}{(0.25m,10$^\circ$) / (0.5m,10$^\circ$) / (1.0m,10$^\circ$)} \\
    \midrule 
    MNN       & 30.3 / 48.5 / 57.1 & 23.7 / 38.2 / 45.0 \\
    SP + LG   & 44.9 / 66.2 / 78.8 & 46.0 / 74.0 / 77.1 \\
    SP + SG   & 44.4 / 64.1 / 75.8 & 42.7 / 67.9 / 73.3 \\
    SP + DG   & 46.5 / 67.2 / 78.3 & 49.6 / 71.8 /76.3 \\
    LoFTR     & 47.5 / 72.2 / 84.8 & 54.2 / 74.8 / \textbf{85.5} \\
    ASpanFormer & 51.5 / \textbf{73.7} / 86.0 & 55.0 / 74.0 /81.7 \\
    JamMa     & 46.0 / 69.7 / 83.3 & 51.1 / 71.8 /77.1 \\
    Ours      & \textbf{52.5} / 72.7 / \textbf{87.4}  & \textbf{56.5} / \textbf{77.1} / 83.2 \\
    \bottomrule
  \end{tabular}
\end{adjustbox}
  \caption{Visual localization results on the InLoc.}
  \label{tab:duc_results}
\end{table}
\noindent \textbf{Visual Localization.} We evaluate visual localization on the DUC1 and DUC2 scenes of InLoc~\cite{InLoc} using the standard HLoc~\cite{HLoc} pipeline, and report pose recall at $(0.25\,\mathrm{m},10^\circ)$, $(0.5\,\mathrm{m},10^\circ)$, and $(1.0\,\mathrm{m},10^\circ)$. As shown in Table~\ref{tab:duc_results}, our method achieves the best recall on DUC1 at the strictest and loosest thresholds and consistently outperforms JamMa. On DUC2, it obtains the best recall at the first two thresholds, demonstrating reliable correspondence estimation for indoor visual localization.

\subsection{Ablations and Prior Prediction  Analysis}

As shown in Table~\ref{tab:ablation_scan}, we conduct ablation studies on MegaDepth. Here, Len. denotes the scan length, the number of tokens processed during scanning. Removing the prior-guided map or PMVCA degrades performance, validating the effectiveness of guided interaction and privileged context adaptation. Replacing CUS with Mamba scans (JEGO, EVMamba, and VMamba) also causes consistent drops, demonstrating the advantage of the proposed reference-centered topology. Moreover, the mixed variants with horizontal (H) and vertical (V) scans verify that the gain comes from the coherent CUS design rather than simply combining directional scans. Reducing the interaction layers to $L=3$ still achieves competitive performance. We further analyze the predicted prior maps, where the improved prediction quality across PIMM layers confirms its ability to identify match-relevant regions and guide interaction toward informative areas.
\begin{table}[!htbp]
\renewcommand{\arraystretch}{0.85}
\centering 
\setlength{\tabcolsep}{4pt} 
\begin{adjustbox}{max width=\linewidth}
\begin{tabular}{@{}llccc@{}} 
\toprule 
\raisebox{-2ex}[0pt][0pt]{Method} &\raisebox{-2ex}[0pt][0pt]{Len.} & \multicolumn{3}{c}{Pose est. AUC $\uparrow$} \\
\cmidrule(lr){3-5}
 & & @5$^\circ$ & @10$^\circ$ & @20$^\circ$ \\
\midrule
\textbf{Ours Full} &$N$ & \textbf{65.2}   & \textbf{78.2} & \textbf{87.1} \\
1. w/o prior-guided map  & $N$  & 64.8 & 77.9 & 87.0 \\
2. w/ JEGO scan          & $N$  & 64.4 & 77.6 & 86.7 \\
3. w/o PMVCA             & $N$  & 64.9 & 78.0 & 86.9 \\
4. w/ EVMamba scan       & $N$  & 64.6 & 77.7 & 86.7 \\
5. w/ VMamba scan        & $4N$ & 64.4 & 77.3 & 86.5 \\
6. H-JEGO + V-CUBIC      & $N$  & 64.4 & 77.7 & 86.8 \\
7. H-CUBIC + V-JEGO      & $N$  & 64.7 & 77.7 & 86.8 \\
8. Set Layer $L=3$       & $N$  & 64.9 & 77.6 & 86.9 \\

\midrule
\multicolumn{5}{c}{
\begin{tabular}{@{}cccc@{}}
PIMM Layer & AP$\uparrow$ & Precision@0.5$\uparrow$ & Recall@0.5$\uparrow$ \\
\midrule
0  & 0.893 & 0.832 & 0.799\\
1  & 0.917 & 0.847 & 0.828\\
2  & 0.924 & 0.855 & 0.832\\

\end{tabular}

}\\
\bottomrule 
\end{tabular}
\end{adjustbox} 
\caption{Ablations and prior map analysis on MegaDepth.} 
\label{tab:ablation_scan} 
\end{table}

\FloatBarrier
\section{Conclusion}
This paper presents CUPID, a detector-free Mamba-based framework for feature matching. By combining Cubic Unfolding Scan with prior-guided interaction, CUPID improves pairwise relational modeling and cross-image information propagation while offering superior efficiency over attention-based methods. More details of PIMM, PMVCA and more experiments are provided in the supplementary material.

%% file: references.bib
@inproceedings{Woo2023ConvNeXtV2,
  author    = {Sanghyun Woo and Shoubhik Debnath and Ronghang Hu and Xinlei Chen and Zhuang Liu and In So Kweon and Saining Xie},
  title     = {ConvNeXt {V2}: Co-designing and Scaling ConvNets with Masked Autoencoders},
  booktitle = {Proceedings of the {IEEE/CVF} Conference on Computer Vision and Pattern Recognition},
  pages     = {16133--16142},
  year      = 2023
}

@inproceedings{ELoFTR,
  author    = {Yifan Wang and Xingyi He and Sida Peng and Dongli Tan and Xiaowei Zhou},
  title     = {Efficient LoFTR: Semi-Dense Local Feature Matching with Sparse-Like Speed},
  booktitle = {Proceedings of the {IEEE/CVF} Conference on Computer Vision and Pattern Recognition},
  pages     = {21666-21675},
  year      = 2024
}

@inproceedings{LoFTR,
  author    = {Jiaming Sun and Zehong Shen and Yuang Wang and Hujun Bao and Xiaowei Zhou},
  title     = {LoFTR: Detector-Free Local Feature Matching With Transformers},
  booktitle = {Proceedings of the {IEEE/CVF} International Conference on Computer Vision},
  pages     = {8922-8931},
  year      = 2021
}

@inproceedings{XoFTR,
  author    = {Önder Tuzcuoğlu and Aybora Köksal and Buğra Sofu and Sinan Kalkan and A. Aydin Alatan},
  title     = {XoFTR: Cross-modal Feature Matching Transformer},
  booktitle = {Proceedings of the {IEEE/CVF} International Conference on Computer Vision},
  pages     = {4275-4286},
  year      = 2024
}

@inproceedings{JamMa,
  author    = {Xiaoyong Lu and Songlin Du},
  title     = {Ultra-Lightweight Local Feature Matching with Joint Mamba},
  booktitle = {Proceedings of the {IEEE/CVF} Conference on Computer Vision and Pattern Recognition},
  pages     = {14934-14943},
  year      = {2025}
}

@inproceedings{SuperPoint,
  author    = {Daniel DeTone and Tomasz Malisiewicz and Andrew Rabinovich},
  title     = {SuperPoint: Self-Supervised Interest Point Detection and Description},
  booktitle = {Proceedings of the {IEEE/CVF} International Conference on Computer Vision Workshops},
  pages     = {224-236},
  year      = 2018
}

@inproceedings{SuperGlue,
  author    = {Paul-Edouard Sarlin and Daniel DeTone and Tomasz Malisiewicz and Andrew Rabinovich},
  title     = {SuperGlue: Learning Feature Matching With Graph Neural Networks},
  booktitle = {Proceedings of the {IEEE/CVF} International Conference on Computer Vision},
  pages     = {4938-4947},
  year      = 2020
}

@inproceedings{DiffGlue,
  author    = {Shihua Zhang and Jiayi Ma},
  title     = {Diffglue: Diffusion-Aided Image Feature Matching},
  booktitle = {Proceedings of the 32nd ACM International Conference on Multimedia},
  pages     = {8451-8460},
  year      = 2024
}

@inproceedings{FAST,
  author    = {Edward Rosten and Tom Drummond},
  title     = {Machine Learning for High-Speed Corner Detection},
  booktitle = {European Conference on Computer Vision},
  pages     = {430-443},
  year      = 2006
}

@inproceedings{ORB,
  author    = {Ethan Rublee and Vincent Rabaud and Kurt Konolige and Gary Bradski},
  title     = {ORB: An Efficient Alternative to SIFT or SURF},
  booktitle = {2011 International Conference on Computer Vision},
  pages     = {2564-2571},
  year      = 2011
}

@article{SIFT,
  author  = {David G. Lowe},
  title   = {Distinctive Image Features from Scale-Invariant Keypoints},
  journal = {International Journal of Computer Vision},
  volume  = {60},
  number  = {2},
  pages   = {91-110},
  year    = {2004}
}

@inproceedings{ContextDesc,
  author    = {Zixin Luo and Tianwei Shen and Lei Zhou and Jiahui Zhang and Yao Yao and Shiwei Li and Tian Fang and Long Quan},
  title     = {ContextDesc: Local Descriptor Augmentation with Cross-Modality Context},
  booktitle = {Proceedings of the {IEEE/CVF} Conference on Computer Vision and Pattern Recognition},
  pages     = {2527-2536},
  year      = {2019}
}

@inproceedings{XFeat,
  author    = {Guilherme Potje and Felipe Cadar and Andr{\'e} Araujo and Renato Martins and Erickson R. Nascimento},
  title     = {XFeat: Accelerated Features for Lightweight Image Matching},
  booktitle = {Proceedings of the {IEEE/CVF} Conference on Computer Vision and Pattern Recognition},
  pages     = {2682-2691},
  year      = {2024}
}

@inproceedings{D2Net,
  author    = {Mihai Dusmanu and Ignacio Rocco and Tomas Pajdla and Marc Pollefeys and Josef Sivic and Akihiko Torii and Torsten Sattler},
  title     = {D2-Net: A Trainable CNN for Joint Description and Detection of Local Features},
  booktitle = {Proceedings of the {IEEE/CVF} Conference on Computer Vision and Pattern Recognition},
  pages     = {8092-8101},
  year      = {2019}
}

@article{ALIKE,
  author  = {Xiaoming Zhao and Xingming Wu and Jinyu Miao and Weihai Chen and Peter C. Y. Chen and Zhengguo Li},
  title   = {ALIKE: Accurate and Lightweight Keypoint Detection and Descriptor Extraction},
  journal = {IEEE Transactions on Multimedia},
  volume  = {25},
  pages   = {3101-3112},
  year    = {2022}
}

@article{ALIKED,
  author  = {Xiaoming Zhao and Xingming Wu and Weihai Chen and Peter C. Y. Chen and Qingsong Xu and Zhengguo Li},
  title   = {ALIKED: A Lighter Keypoint and Descriptor Extraction Network via Deformable Transformation},
  journal = {IEEE Transactions on Instrumentation and Measurement},
  volume  = {72},
  pages   = {1-16},
  year    = {2023}
}

@inproceedings{LightGlue,
  author    = {Philipp Lindenberger and Paul-Edouard Sarlin and Marc Pollefeys},
  title     = {LightGlue: Local Feature Matching at Light Speed},
  booktitle = {Proceedings of the {IEEE/CVF} International Conference on Computer Vision},
  pages     = {17627-17638},
  year      = {2023}
}

@inproceedings{DKM,
  author    = {Johan Edstedt and Ioannis Athanasiadis and M{\aa}rten Wadenb{\"a}ck and Michael Felsberg},
  title     = {DKM: Dense Kernelized Feature Matching for Geometry Estimation},
  booktitle = {Proceedings of the {IEEE/CVF} Conference on Computer Vision and Pattern Recognition},
  pages     = {17765-17775},
  year      = {2023}
}

@inproceedings{MatchFormer,
  author    = {Qing Wang and Jiaming Zhang and Kailun Yang and Kunyu Peng and Rainer Stiefelhagen},
  title     = {MatchFormer: Interleaving Attention in Transformers for Feature Matching},
  booktitle = {Proceedings of the Asian Conference on Computer Vision},
  pages     = {2746-2762},
  year      = {2022}
}

@inproceedings{ASpanFormer,
  author    = {Hongkai Chen and Zixin Luo and Lei Zhou and Yurun Tian and Mingmin Zhen and Tian Fang and David McKinnon and Yanghai Tsin and Long Quan},
  title     = {ASpanFormer: Detector-Free Image Matching with Adaptive Span Transformer},
  booktitle = {European Conference on Computer Vision},
  pages     = {20-36},
  year      = {2022}
}

@inproceedings{PRISM,
  author    = {Xudong Cai and Yongcai Wang and Lun Luo and Minhang Wang and Deying Li and Jintao Xu and Weihao Gu and Rui Ai},
  title     = {Progressive Dependency maxImization for Scale-Invariant image Matching},
  booktitle = {Proceedings of the 32nd ACM International Conference on Multimedia},
  pages     = {5250-5259},
  year      = {2024}
}

@inproceedings{IMD,
  author    = {Yuhan Liu and Jingwen Fu and Yang Wu and Kangyi Wu and Pengna Li and Jiayi Wu and Sanping Zhou and Jingmin Xin},
  title     = {Mind the Gap: Aligning Vision Foundation Models to Image Feature Matching},
  booktitle = {Proceedings of the {IEEE/CVF} International Conference on Computer Vision},
  pages     = {20313-20323},
  year      = {2025}
}

@inproceedings{CasP_Peiqi,
  author    = {Peiqi Chen and Lei Yu and Yi Wan and Yingying Pei and Xinyi Liu and Yongxiang Yao and Yingying Zhang and Lixiang Ru and Liheng Zhong and Jingdong Chen and Ming Yang and Yongjun Zhang},
  title     = {CasP: Improving Semi-Dense Feature Matching Pipeline Leveraging Cascaded Correspondence Priors for Guidance},
  booktitle = {Proceedings of the {IEEE/CVF} International Conference on Computer Vision},
  pages     = {28063-28072},
  year      = {2025}
}

@inproceedings{S4,
  author    = {Albert Gu and Karan Goel and Christopher R{\'e}},
  title     = {Efficiently Modeling Long Sequences with Structured State Spaces},
  booktitle = {International Conference on Learning Representations},
  year      = {2022}
}

@inproceedings{Mamba,
  author    = {Albert Gu and Tri Dao},
  title     = {Mamba: Linear-Time Sequence Modeling with Selective State Spaces},
  booktitle = {First Conference on Language Modeling},
  year      = {2024}
}

@book{LinearSystem,
  author    = {Robert L. Williams II and Douglas A. Lawrence},
  title     = {Linear State-Space Control Systems},
  publisher = {John Wiley \& Sons},
  year      = {2007}
}

@inproceedings{VisionMamba,
  author    = {Lianghui Zhu and Bencheng Liao and Qian Zhang and Xinlong Wang and Wenyu Liu and Xinggang Wang},
  title     = {Vision Mamba: Efficient Visual Representation Learning with Bidirectional State Space Model},
  booktitle = {Proceedings of the 41st International Conference on Machine Learning},
  pages     = {62429-62442},
  year      = {2024}
}

@inproceedings{VMamba,
  author    = {Yue Liu and Yunjie Tian and Yuzhong Zhao and Hongtian Yu and Lingxi Xie and Yaowei Wang and Qixiang Ye and Jianbin Jiao and Yunfan Liu},
  title     = {VMamba: Visual State Space Model},
  booktitle = {Advances in Neural Information Processing Systems},
  year      = {2024}
}

@inproceedings{EfficientVMamba,
  author    = {Xiaohuan Pei and Tao Huang and Chang Xu},
  title     = {EfficientVMamba: Atrous Selective Scan for Light Weight Visual Mamba},
  booktitle = {Proceedings of the AAAI Conference on Artificial Intelligence},
  volume    = {39},
  number    = {6},
  pages     = {6443-6451},
  year      = {2025}
}

@inproceedings{QuadMamba,
  author    = {Fei Xie and Weijia Zhang and Zhongdao Wang and Chao Ma},
  title     = {QuadMamba: Learning Quadtree-Based Selective Scan for Visual State Space Model},
  booktitle = {Advances in Neural Information Processing Systems},
  volume    = {37},
  year      = {2024}
}

@inproceedings{ViT,
  author    = {Alexey Dosovitskiy and Lucas Beyer and Alexander Kolesnikov and Dirk Weissenborn and Xiaohua Zhai and Thomas Unterthiner and Mostafa Dehghani and Matthias Minderer and Georg Heigold and Sylvain Gelly and Jakob Uszkoreit and Neil Houlsby},
  title     = {An Image is Worth 16x16 Words: Transformers for Image Recognition at Scale},
  booktitle = {International Conference on Learning Representations},
  year      = {2021}
}

@inproceedings{LocalMamba,
  author    = {Tao Huang and Xiaohuan Pei and Shan You and Fei Wang and Chen Qian and Chang Xu},
  title     = {LocalMamba: Visual State Space Model with Windowed Selective Scan},
  booktitle = {European Conference on Computer Vision},
  pages     = {12-22},
  year      = {2024}
}

@misc{LO-RANSAC,
  author       = {Viktor Larsson},
  title        = {PoseLib: Minimal Solvers for Camera Pose Estimation},
  year         = {2020}
}

@inproceedings{MegaDepth,
  author    = {Zhengqi Li and Noah Snavely},
  title     = {MegaDepth: Learning Single-View Depth Prediction from Internet Photos},
  booktitle = {Proceedings of the {IEEE/CVF} Conference on Computer Vision and Pattern Recognition},
  pages     = {2041-2050},
  year      = {2018}
}

@inproceedings{ScanNet,
  author    = {Angela Dai and Angel X. Chang and Manolis Savva and Maciej Halber and Thomas A. Funkhouser and Matthias Nie{\ss}ner},
  title     = {ScanNet: Richly-Annotated 3D Reconstructions of Indoor Scenes},
  booktitle = {Proceedings of the {IEEE/CVF} Conference on Computer Vision and Pattern Recognition},
  pages     = {2432-2443},
  year      = {2017}
}

@inproceedings{HPatches,
  author    = {Vassileios Balntas and Karel Lenc and Andrea Vedaldi and Krystian Mikolajczyk},
  title     = {HPatches: A Benchmark and Evaluation of Handcrafted and Learned Local Descriptors},
  booktitle = {Proceedings of the {IEEE/CVF} Conference on Computer Vision and Pattern Recognition},
  pages     = {5173-5182},
  year      = {2017}
}

@article{ORBSLAM,
  author  = {Ra{\'u}l Mur-Artal and J. M. M. Montiel and Juan D. Tard{\'o}s},
  title   = {ORB-SLAM: A Versatile and Accurate Monocular SLAM System},
  journal = {IEEE Transactions on Robotics},
  volume  = {31},
  number  = {5},
  pages   = {1147-1163},
  year    = {2015}
}

@inproceedings{GoodFeaturesSLAM,
  author    = {Guangcong Zhang and Patricio A. Vela},
  title     = {Good Features to Track for Visual SLAM},
  booktitle = {Proceedings of the {IEEE/CVF} Conference on Computer Vision and Pattern Recognition},
  pages     = {1373--1382},
  year      = {2015}
}

@inproceedings{SfMRevisited,
  author    = {Johannes L. Sch{\"o}nberger and Jan-Michael Frahm},
  title     = {Structure-from-Motion Revisited},
  booktitle = {Proceedings of the {IEEE/CVF} Conference on Computer Vision and Pattern Recognition},
  pages     = {4104-4113},
  year      = {2016}
}

@inproceedings{DetectorFreeSfM,
  author    = {Xingyi He and Jiaming Sun and Yifan Wang and Sida Peng and Qixing Huang and Hujun Bao and Xiaowei Zhou},
  title     = {Detector-Free Structure from Motion},
  booktitle = {Proceedings of the {IEEE/CVF} Conference on Computer Vision and Pattern Recognition},
  pages     = {21594-21603},
  year      = {2024}
}

@inproceedings{PixSfM,
  author    = {Philipp Lindenberger and Paul-Edouard Sarlin and Viktor Larsson and Marc Pollefeys},
  title     = {Pixel-Perfect Structure-from-Motion with Featuremetric Refinement},
  booktitle = {Proceedings of the {IEEE/CVF} International Conference on Computer Vision},
  pages     = {5967-5977},
  year      = {2021}
}

@inproceedings{DELG,
  author    = {Bingyi Cao and Andr{\'e} Araujo and Jack Sim},
  title     = {Unifying Deep Local and Global Features for Image Search},
  booktitle = {European Conference on Computer Vision},
  pages     = {726-743},
  year      = {2020}
}

@inproceedings{CVNet,
  author    = {Seongwon Lee and Hongje Seong and Suhyeon Lee and Euntai Kim},
  title     = {Correlation Verification for Image Retrieval},
  booktitle = {Proceedings of the {IEEE/CVF} Conference on Computer Vision and Pattern Recognition},
  pages     = {5374-5384},
  year      = {2022}
}

@article{DeepMatchingSurvey,
  author  = {Shibiao Xu and Shunpeng Chen and Rongtao Xu and Changwei Wang and Peng Lu and Li Guo},
  title   = {Local Feature Matching Using Deep Learning: A Survey},
  journal = {Information Fusion},
  volume  = {107},
  year    = {2024}
}

@inproceedings{Homography,
  author    = {Lei Yu and Yingying Zhang and Jiangwei Lao and Lixiang Ru and Liheng Zhong and Jingdong Chen and Yu Zhang and Ming Yang},
  title     = {Achieving Dense Feature Matching with Semi-Dense Efficiency by Homography Estimation},
  booktitle = {Proceedings of the AAAI Conference on Artificial Intelligence},
  pages     = {7952-7960},
  year      = {2025}
}

@inproceedings{DeDoDeV2,
  author    = {Johan Edstedt and Georg B{\"o}kman and Zhenjun Zhao},
  title     = {DeDoDe v2: Analyzing and Improving the DeDoDe Keypoint Detector},
  booktitle = {Proceedings of the {IEEE/CVF} Conference on Computer Vision and Pattern Recognition},
  pages     = {4245-4253},
  year      = {2024}
}

@inproceedings{Johan,
  author    = {Johan Edstedt and Qiyu Sun and Georg B{\"o}kman and M{\aa}rten Wadenb{\"a}ck and Michael Felsberg},
  title     = {RoMa: Robust Dense Feature Matching},
  booktitle = {Proceedings of the {IEEE/CVF} Conference on Computer Vision and Pattern Recognition},
  pages     = {19790-19800},
  year      = {2024}
}

@article{JohanV2,
  author  = {Johan Edstedt and David Nordstr{\"o}m and Yushan Zhang and Georg B{\"o}kman and Jonathan Astermark and Viktor Larsson and Anders Heyden and Fredrik Kahl and M{\aa}rten Wadenb{\"a}ck and Michael Felsberg},
  title   = {RoMa v2: Harder Better Faster Denser Feature Matching},
  journal = {arXiv preprint arXiv:2511.15706},
  year    = {2025}
}

@inproceedings{CoMatch,
  author    = {Zizhuo Li and Yifan Lu and Linfeng Tang and Shihua Zhang and Jiayi Ma},
  title     = {CoMatch: Dynamic Covisibility-Aware Transformer for Bilateral Subpixel-Level Semi-Dense Image Matching},
  booktitle = {Proceedings of the {IEEE/CVF} International Conference on Computer Vision},
  pages     = {18521-18530},
  year      = {2025}
}

@inproceedings{InLoc,
  author    = {Hajime Taira and Masatoshi Okutomi and Torsten Sattler and Mircea Cimpoi and Marc Pollefeys and Josef Sivic and Tomas Pajdla and Akihiko Torii},
  title     = {InLoc: Indoor Visual Localization with Dense Matching and View Synthesis},
  booktitle = {Proceedings of the {IEEE/CVF} Conference on Computer Vision and Pattern Recognition},
  pages     = {7199-7209},
  year      = {2018}
}

@inproceedings{HLoc,
  author    = {Paul-Edouard Sarlin and Cesar Cadena and Roland Siegwart and Marcin Dymczyk},
  title     = {From Coarse to Fine: Robust Hierarchical Localization at Large Scale},
  booktitle = {Proceedings of the {IEEE/CVF} Conference on Computer Vision and Pattern Recognition},
  pages     = {12716-12725},
  year      = {2019}
}

@article{VGGTOmega,
  author  = {Jianyuan Wang and Minghao Chen and Shangzhan Zhang and Nikita Karaev and Johannes Sch{\"o}nberger and Patrick Labatut and Piotr Bojanowski and David Novotny and Andrea Vedaldi and Christian Rupprecht},
  title   = {VGGT-$\Omega$},
  journal = {arXiv preprint arXiv:2605.15195},
  year    = {2026}
}

@inproceedings{focalloss,
  author    = {Tsung-Yi Lin and Priya Goyal and Ross Girshick and Kaiming He and Piotr Doll{\'a}r},
  title     = {Focal Loss for Dense Object Detection},
  booktitle = {Proceedings of the {IEEE/CVF} International Conference on Computer Vision},
  pages     = {2980--2988},
  year      = {2017}
}
